\documentclass{article}
\usepackage{iclr2027_conference,times}
\setcitestyle{numbers,square,comma,sort&compress}
\usepackage{hyperref}
\hypersetup{hidelinks}
\usepackage{url}
\usepackage{amsmath,amssymb}
\usepackage{booktabs}
\usepackage{graphicx}
\usepackage{xcolor}
\usepackage{makecell}
\usepackage{multirow}
\usepackage{xcolor}
\usepackage{float}

\title{GLANCE: Global–Local Alignment of Neural and Contextual Embeddings for Brain–Language Sentence Retrieval%:\\
}
\author{
Mehrnaz Asadi$^{1,*}$,
Parsa Razmara$^{2,*}$,
Saba A. Farahani$^{1}$,
S. Alireza Seyyed Mousavi$^{1}$, \\
Hung Cao$^{1}$,
Amir M. Rahmani$^{1}$,
Terence D. Sanger$^{1}$ \\
\\
$^{1}$University of California, Irvine \\
$^{2}$University of Southern California \\
\\
$^{*}$Equal contribution
}
\iclrfinalcopy

\begin{document}
\maketitle

\begin{abstract}
Identifying heard language from neural activity requires models that
align distributed, time-varying brain signals with linguistic
representations. We introduce GLANCE (Global--Local Alignment of
Neural and Contextual Embeddings), a framework for sentence retrieval
from stereo-electroencephalography (sEEG) recorded during naturalistic movie viewing.
GLANCE combines recurrent temporal encoding
and spatial attention with complementary global and local matching
pathways. The global pathway aligns a neural sentence representation
with candidate sentence embeddings, while the local pathway compares
time-resolved neural features with contextual candidate-word embeddings,
without requiring word-onset supervision or a fixed word-to-time
alignment.
Training combines a multi-positive contrastive objective
that accounts for repeated transcripts, lightweight adaptation of
frozen text features, and paired full and partially masked neural views.
We evaluate GLANCE on 13 recordings from four Brain Treebank
participants using temporally blocked splits.
Under 100-way within-movie retrieval, GLANCE achieves
subject-averaged Recall@10 of 15.13\% with standard candidates
and 14.20\% with duration-matched candidates.
Mean Recall@10 exceeds the 10\% random-ranking reference
in all 13 recordings under both protocols.
These findings support global--local embedding alignment for
retrieving heard sentences from intracranial activity during
naturalistic movie viewing.
\end{abstract}

\section{Introduction}

Can neural activity recorded during naturalistic listening identify
which sentence a person heard? Recent approaches connect intracranial
recordings to pretrained speech and language representations, enabling
speech retrieval and reconstruction of perceived language
\citep{evanson2025minutes,shams2025neuro2semantic}. Naturalistic
listening presents a demanding setting for this task: utterances vary
in wording, duration, and context, while neural responses unfold across
time and recording sites. Brain Treebank \citep{wang2024braintreebank},
which pairs stereo-electroencephalography (sEEG) during movie viewing
with aligned dialogue transcripts, provides an opportunity to study
sentence identification within ongoing conversations and audiovisual
context.

We formulate the problem as sentence retrieval. Given the neural
activity associated with a heard sentence, a model ranks its transcript
among alternative candidates. This formulation evaluates neural--text
matching through an explicit candidate set and a known chance level,
without requiring text generation. DEEPER and its successor BPR learn
cross-modal representations for passage retrieval from scalp EEG
during reading, using word-aligned neural features derived from
eye-tracking fixations \citep{mcguire2024deeper,mcguire2025bpr}.
Our setting instead uses sentence windows from sEEG during movie
viewing. SSENSE addresses this setting by encoding individual electrode
spectrograms, averaging their representations, and aligning the result
with frozen CLIP text embeddings \citep{liu2025ssense}. Although its
spectrogram encoder captures time--frequency patterns, its final
matching score compares one pooled neural representation with one
sentence embedding. This leaves an opportunity to retain time-resolved
neural features and use them to assess individual candidate words
alongside the sentence as a whole.

The central question is how to combine these two levels of evidence.
A sentence embedding provides a representation of the complete
utterance, while contextual word embeddings allow individual words
to contribute explicitly to the matching score. BrainMosaic combines
semantic-unit prediction with sentence-level supervision to guide
language reconstruction \citep{li2026brainmosaic}, illustrating the
relevance of modeling multiple linguistic scales. Here, we investigate
their combination directly within retrieval: each candidate is scored
both by its overall compatibility with the neural window and by the
compatibility of its words with time-resolved neural features.
The challenge is to obtain useful word-level evidence without
prescribing when each word must align with the neural response.

We introduce \textbf{GLANCE (Global--Local Alignment of Neural and
Contextual Embeddings)}, a framework for brain--language alignment
that combines sentence-level and contextual word-level matching through a shared neural encoder
to retrieve heard sentences from sEEG. GLANCE
processes superlet time--frequency representations of sEEG,
organizing contacts by their recording leads. Lead-specific recurrent
networks model temporal activity within each lead, and a spatial
Transformer integrates their outputs at each time bin. The resulting
sequence supports two pathways. A global pathway summarizes the
neural window for sentence-level alignment. A local pathway preserves
time-resolved features and compares them with the contextual word
embeddings of each candidate transcript. Soft pooling over neural
time bins, followed by averaging over candidate words, produces a
local score that is combined with the global similarity. This
matching mechanism requires neither word-onset supervision nor
a fixed word-to-time alignment.

Sentence and word representations are supplied by frozen
EmbeddingGemma, with a residual sentence adapter and a learned word
projection adapting the cached features for neural matching.
We train GLANCE with a symmetric multi-positive contrastive
objective that treats repeated transcripts as positives.
A second, partially masked neural view is aligned with the same
sentence targets and encouraged to agree with the full-view
representation. Together, these objectives train the shared encoder
to support sentence retrieval using both global alignment and
local matching evidence.

We evaluate GLANCE on 13 recordings from four Brain Treebank
participants, using temporally blocked splits.
Under 100-way within-movie retrieval, mean Recall@10 reaches
15.13\% with standard candidates and 14.20\% with duration-matched
candidates, with participants weighted equally. Recording-level
mean Recall@10 exceeds the 10\% random-ranking reference in all
13 recordings under both protocols.

We further assess GLANCE through baseline comparisons and
retrained component ablations on four recordings, one from each
participant, examining the contributions of the local pathway and
temporal masking. Additional controls investigate movie position
and neural-input duration. Cross-movie experiments across all four
participants and all 13 recordings assess both retrieval without
paired target-movie training examples and the benefit of incorporating
other movies when target-movie training data are available.

Our contributions are:
\begin{itemize}
    \item GLANCE, a framework for sentence retrieval from sEEG
    that combines lead-wise spatiotemporal encoding with
    sentence-level alignment and contextual word-level
    matching, without word-onset supervision.

    \item An evaluation across four participants and 13 movie
    recordings using temporally blocked splits and both
    standard and duration-matched 100-way retrieval,
    complemented by baseline comparisons and retrained
    component ablations on four recordings, controls
    examining movie position and neural-input duration,
    and within-participant cross-movie experiments.
\end{itemize}

% \begin{figure}[t]
% \centering
% \includegraphics[width=\textwidth]{fig1_collapse.pdf}
% \caption{Retrieval AUC before and after restricting each query to candidates of
% similar spoken duration. Two neural models lose most of their margin over
% chance. A synthetic control calibrated to the same starting AUC, but built so
% that it cannot use duration, keeps its score. Subject 9, ten seeds. BrainMosaic
% is at chance in both settings for reasons given in Section~\ref{sec:metric}.}
% \label{fig:collapse}
% \end{figure}

\section{Related work}
\label{sec:related}

\paragraph{Language decoding and retrieval.}
Pretrained speech and language representations have enabled several
approaches to decoding perceived language from neural activity.
EEG-to-text models generate words with a pretrained sequence decoder
\citep{wang2022eeg2text,duan2023dewave}, \citet{tang2023semantic}
reconstruct continuous language from fMRI with a language-model prior,
and Neuro2Semantic maps intracranial recordings to sentence embeddings
and reconstructs text through embedding inversion
\citep{shams2025neuro2semantic}. Retrieval approaches instead identify
the corresponding stimulus among alternatives:
\citet{defossez2023decoding} align MEG and EEG with pretrained speech
representations to retrieve heard speech segments, while
\citet{evanson2025minutes} learn neural--speech alignment from extended
naturalistic sEEG recordings. These formulations address related but
distinct objectives: reconstructing linguistic content and identifying
it within a candidate set. Evaluation also requires care. In the
EEG-to-text systems they examined, \citet{jo2024eegtotext} found that
teacher forcing inflated reported performance and that noise inputs
could yield scores comparable to EEG. Our study uses sentence retrieval
to evaluate neural--text compatibility directly, with explicit candidate
sets and a defined chance level.
\paragraph{From reading EEG to heard-sentence retrieval.}
DEEPER and its subsequent BPR formulation use contrastive dual encoders
to retrieve text passages from scalp EEG recorded during reading
\citep{mcguire2024deeper,mcguire2025bpr}. Their neural inputs comprise
sequences of word-level band-power features obtained through
eye-tracking fixations. BPR additionally adapts a frozen text encoder
with a trainable layer. In our listening setting, the model receives a
complete sentence window, and word-level matching operates without
fixation-segmented neural inputs. Brain Treebank provides a setting
for studying this problem through sEEG recorded during movie viewing
and aligned dialogue transcripts \citep{wang2024braintreebank};
Neuroprobe builds on the corpus to benchmark decoding of stimulus
properties \citep{zahorodnii2025neuroprobe}. Closest to our retrieval
task, SSENSE encodes each electrode's superlet spectrogram with a shared
convolutional network, averages electrode embeddings with equal weight,
and aligns the result with frozen CLIP text features
\citep{liu2025ssense}. Its encoder captures time--frequency patterns, but
its retrieval score compares one pooled neural representation with one
sentence embedding. This leaves open how time-resolved evidence for
individual candidate words can contribute alongside sentence-level
similarity. We adapt SSENSE, DEEPER, BPR, and the sentence-embedding
pathway of BrainMosaic to our protocol as baselines
(Section~\ref{sec:setup}).

\paragraph{Representations of intracranial activity.}
The spatial organization of sEEG introduces a further modeling
consideration: recording sites are sparse, and their number and
placement depend on clinical needs, so there is no shared montage across
participants \citep{chau2025popt,javadzadeh2025functionalembed}. Moreover, neural dynamics exhibit frequency-dependent and
region-specific structure
\citep{mousavi2025behaviorally,kasiri2025optimized},
motivating models that account for both temporal activity
and spatial organization. BrainBERT learns contextual
representations of intracranial time--frequency signals through masked
self-supervised training \citep{wang2023brainbert}, while Population
Transformer learns to aggregate temporal embeddings across variable
electrode ensembles \citep{chau2025popt}. Related approaches model the temporal dynamics and interactions
of individual brain regions
\citep{asadi2026bace,asadi2025graph},
as well as shared and region-specific neural representations
\citep{soroushmojdehi2025,soroushmojdehiinterpreting}. The sEEGnificant
model applies temporal attention within electrodes before combining
information across electrodes using their three-dimensional coordinates
\citep{mentzelopoulos2024sEEGnificant}. Du-IN groups channels from
selected brain regions into regional representations for masked
pretraining and spoken-word classification \citep{zheng2024duin}. These
approaches establish the value of considering how recording sites are
represented and combined. GLANCE uses recording leads as the grouping
unit, with temporal modeling within leads and attention across leads,
to produce a shared sequence for sentence-level and word-level
retrieval.

\paragraph{Global and local cross-modal matching.}
Sentence-level alignment measures the overall compatibility between a
neural recording and a candidate transcript, but does not explicitly
score the neural evidence for individual candidate words. VL-JEPA
provides a related precedent for predicting text representations from
another modality and comparing them in an embedding space
\citep{chen2026vljepa}. GLANCE likewise matches neural and textual
representations in embedding space, combining whole-sentence
similarity with contextual word-level matching. Related work uses
multiple linguistic scales for different purposes. BrainMosaic combines
semantic-unit prediction with sentence-level supervision to guide
language-model reconstruction \citep{li2026brainmosaic}; our local
pathway instead contributes candidate-specific word evidence directly
to the retrieval score. The matching mechanism draws on contextual
late interaction in ColBERT \citep{khattab2020colbert} and fine-grained
cross-modal alignment in FILIP and X-CLIP
\citep{yao2022filip,ma2022xclip}. In GLANCE, contextual candidate
word embeddings interact with time-resolved neural embeddings.
Because their temporal correspondence is not prescribed, each word's
compatibility is pooled softly over time, without word-onset supervision
or a discrete word-to-time assignment. GLANCE combines this local
compatibility with whole-sentence alignment through a shared neural
encoder, allowing word-level supervision to participate in
representation learning as well as candidate ranking.

\section{Methods}
\label{sec:methods}

\subsection{Retrieving heard sentences}
\label{sec:problem}

\begin{figure*}[ht]
\centering
\includegraphics[width=1\textwidth]{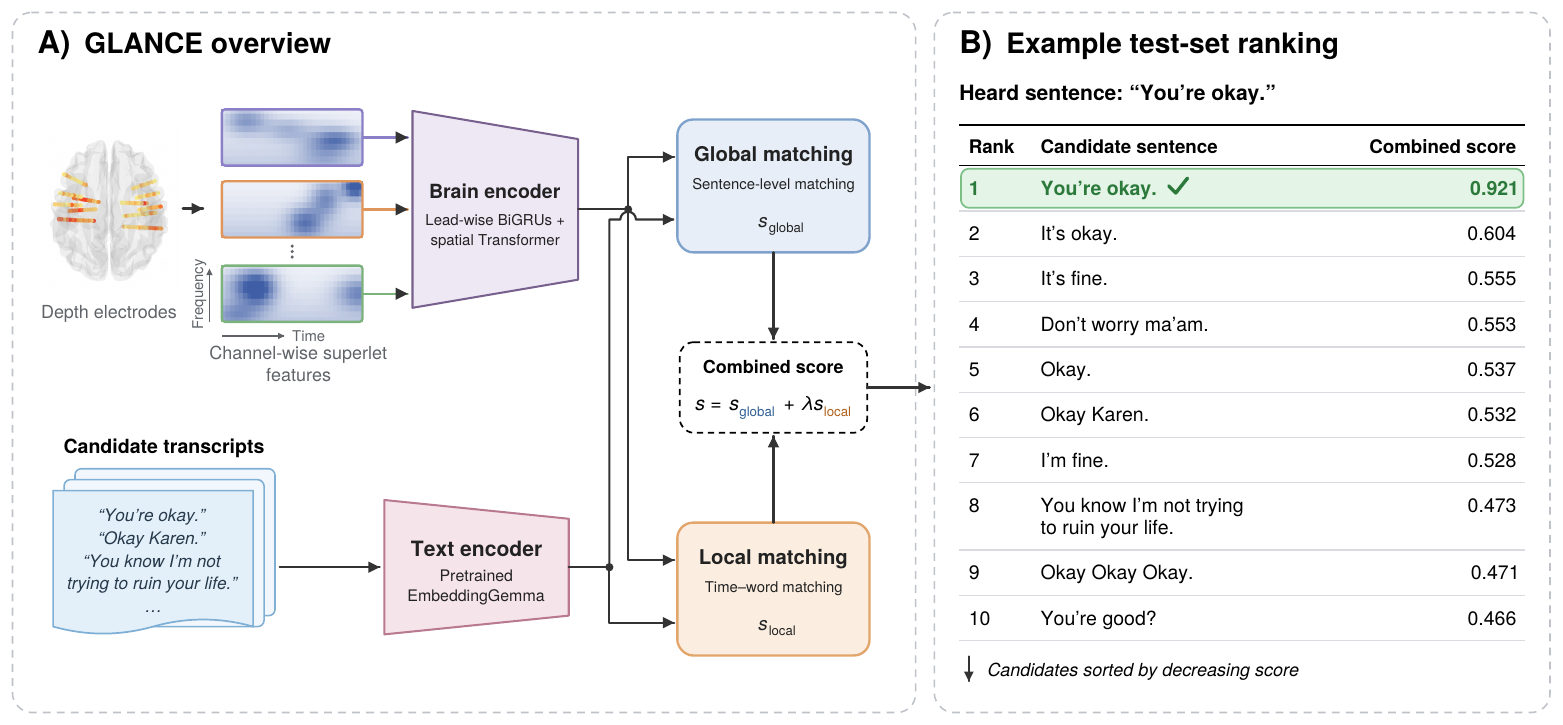}
\caption{\textbf{Retrieving a heard sentence from sEEG.} A lead-structured brain encoder and frozen transcript encoder feed complementary global and local matching pathways. Their scores rank candidate transcripts.}
\label{fig:overview}
\end{figure*}

When a person hears a sentence during a movie, the neural response unfolds over time and across sEEG leads, each carrying multiple contacts along an electrode trajectory. Recovering which sentence was heard therefore poses two problems at once: combining activity distributed over leads and time, and distinguishing transcripts that may share words or meaning. We address these with a lead-structured neural encoder and complementary sentence-level and word-level matching pathways (Fig.~\ref{fig:overview}).

For sentence $i$, let $\mathbf{X}_i\in\mathbb{R}^{C\times F\times T}$ denote sEEG time--frequency features from $C$ channels, $F$ frequencies, and $T$ time bins spanning sentence onset through one second after its offset; let $s_i$ denote the heard sentence's transcript. Given $\mathbf{X}_i$, the model scores and ranks candidate transcripts $s_j$. Retrieval provides a controlled test with an explicit candidate set and chance baseline. The model receives sEEG features and candidate transcript embeddings, but no movie audio.

\subsection{Lead-structured neural encoder}
\label{sec:neural_encoder}
\begin{figure*}[h]
\centering
\includegraphics[width=1\textwidth]{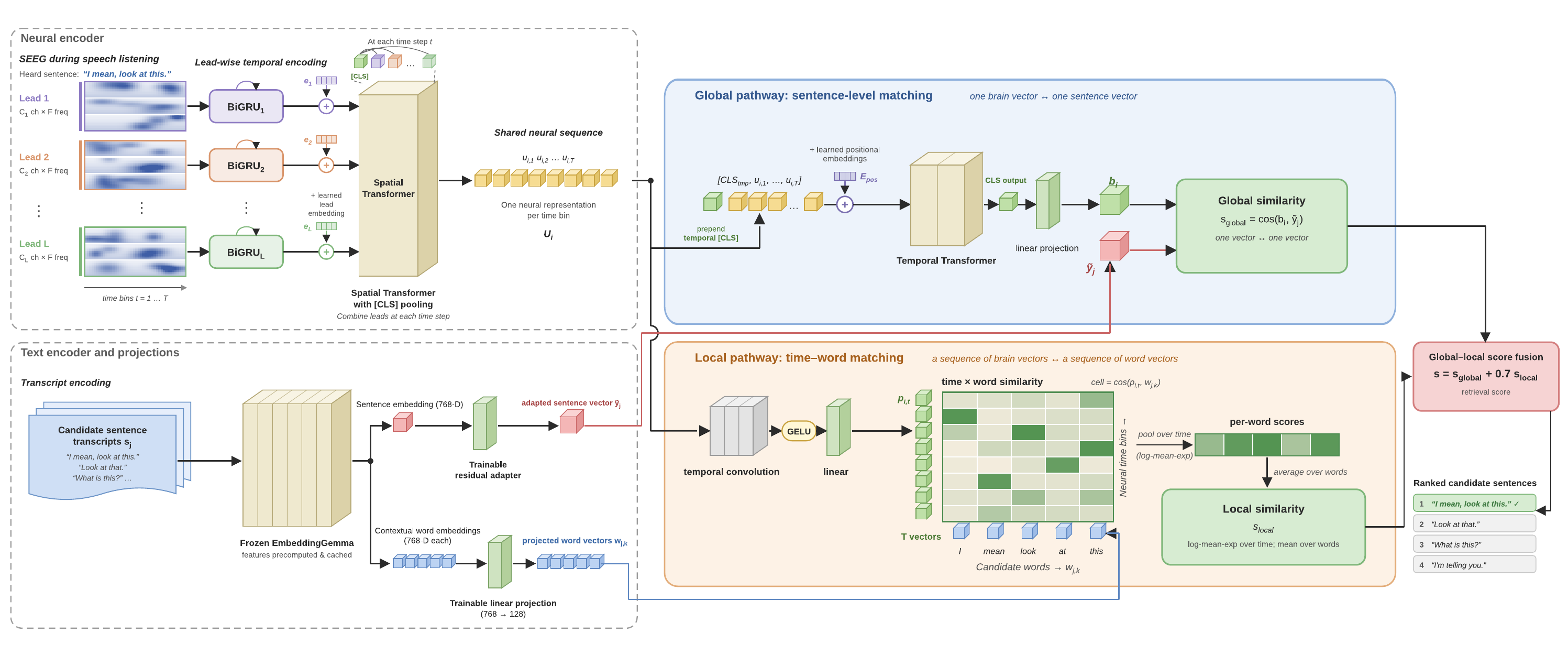}
\caption{\textbf{Neural encoding and global--local matching.} Lead-wise temporal encoding and spatial pooling produce one neural vector per time bin. The global pathway compares a summary of the neural window with a candidate sentence; the local pathway compares time-bin vectors with contextual candidate-word vectors before pooling. Their scores are combined for retrieval.}
\label{fig:model}
\end{figure*}

Contacts on the same lead are spatially close and tend to covary, whereas different leads often sample different regions and differ in number and placement across participants. We therefore use leads as the encoder's spatial units (Fig.~\ref{fig:model}, left). We group channels by lead labels and feed each lead's channel--frequency features over time to a lead-specific bidirectional GRU. A learned lead embedding is added to each output state. At each time bin, a spatial Transformer attends over the lead states and a learned spatial [CLS] token. Its [CLS] output is the shared neural representation $\mathbf{u}_{i,t}\in\mathbb{R}^{256}$; write $\mathbf{U}_i=(\mathbf{u}_{i,1},\ldots,\mathbf{u}_{i,T})$.

Two pathways branch from $\mathbf{U}_i$ (Fig.~\ref{fig:model}, right). The \emph{global pathway} asks which sentence the window resembles as a whole. It prepends a learned temporal [CLS] token, adds learned positional embeddings, applies a temporal Transformer, and projects its [CLS] output to a normalized brain vector $\mathbf{b}_i\in\mathbb{R}^{768}$. The \emph{local pathway} preserves time-resolved evidence: a temporal convolution, GELU, and linear projection produce normalized vectors $\mathbf{p}_{i,t}\in\mathbb{R}^{128}$. Both pathways share the lead and spatial encoder.

\subsection{Transcript representations}
\label{sec:text_encoder}

Frozen EmbeddingGemma \citep{embeddinggemma2025}
supplies a sentence embedding and contextual word embeddings for each candidate transcript; these features are precomputed and cached. A trainable residual adapter maps the sentence embedding to a normalized vector $\widetilde{\mathbf{y}}_j\in\mathbb{R}^{768}$. Its output layer is initialized to zero, so the adapter initially preserves the normalized pretrained embedding. A separate trainable linear projection maps each contextual word embedding to a normalized vector $\mathbf{w}_{j,k}\in\mathbb{R}^{128}$ for word $k$ of candidate $j$.

\subsection{Global--local matching}
\label{sec:matching}
All vectors used for matching have unit norm. The global score is $s^{\mathrm{global}}_{ij}=\langle\mathbf{b}_i,\widetilde{\mathbf{y}}_j\rangle$. Locally, we compare each candidate word with every recorded time bin using $r_{ijtk}=\langle\mathbf{p}_{i,t},\mathbf{w}_{j,k}\rangle$. For the set $\mathcal{T}_i$ of recorded bins and $M_j$ words in candidate $j$, log-mean-exp pooling over time followed by averaging over words gives $a_{ijk}=\eta\log\!\bigl(|\mathcal{T}_i|^{-1}\sum_{t\in\mathcal{T}_i}e^{r_{ijtk}/\eta}\bigr)$ and $s^{\mathrm{local}}_{ij}=M_j^{-1}\sum_{k=1}^{M_j}a_{ijk}$, with $\eta=0.10$.
This score requires neither word-onset labels nor a fixed word-to-time alignment. The final retrieval score is $s_{ij}=s^{\mathrm{global}}_{ij}+\lambda s^{\mathrm{local}}_{ij}$, with $\lambda=0.7$. Score-level fusion also lets us evaluate the two pathways separately.

\subsection{Training and evaluation}
\label{sec:training_eval}

Dialogue contains repeated lines, so trials with identical transcripts should be positives for one another. We use symmetric multi-positive InfoNCE. In a minibatch of size $B$, $P(i)$ contains the indices of all transcripts matching $s_i$ after Unicode and whitespace normalization. For a brain--transcript score matrix $Z$, define
\begin{equation}
\begin{aligned}
\ell_i(Z)&=\log\!\sum_{j=1}^{B}e^{Z_{ij}/\tau}
-\log\!\sum_{j\in P(i)}e^{Z_{ij}/\tau},\\[-2pt]
\mathcal{L}_{\mathrm{sym}}(Z)&=\frac{1}{2B}\sum_{i=1}^{B}
\big[\ell_i(Z)+\ell_i(Z^{\top})\big],\quad\tau=0.07.
\end{aligned}
\label{eq:multipos}
\end{equation}

We score the full window with the combined score matrix $S$. During training, we also encode a second view in which a contiguous four-bin block is replaced by learned, lead-specific mask tokens for 50\% of examples. This view gives a global brain vector $\widehat{\mathbf{b}}_i$ and a global-only score matrix $\widehat{S}^{\mathrm{global}}$ against the same adapted sentence vectors. The objective is
\begin{equation}
\begin{aligned}
\mathcal{L}={}&\tfrac12\mathcal{L}_{\mathrm{sym}}(S)
+\tfrac12\mathcal{L}_{\mathrm{sym}}(\widehat{S}^{\mathrm{global}})\\[-2pt]
&+\frac{0.1}{B}\sum_{i=1}^{B}\big[1-\langle\widehat{\mathbf{b}}_i,
\operatorname{sg}(\mathbf{b}_i)\rangle\big],
\end{aligned}
\label{eq:objective}
\end{equation}
where $\operatorname{sg}$ stops gradients through the full-view target. The local pathway learns from full windows; masking is applied only in training. We optimize the brain network, sentence adapter, and word projector with AdamW while keeping EmbeddingGemma frozen.

We evaluate standard and duration-matched 100-way retrieval
using the candidate-selection procedures described in
Section~\ref{sec:setup}. We report Recall@1, Recall@10,
and mean reciprocal rank. Unless otherwise stated,
GLANCE results use the combined global--local score.
\section{Experiments and results}
\label{sec:experiments}
We evaluate whether the model can retrieve heard sentences from sEEG across multiple participants and movies, how it compares with prior approaches, and what the global and local pathways contribute.
\subsection{Setup}
\label{sec:setup}

\begin{figure}[H]
\centering
\includegraphics[width=0.8\textwidth]{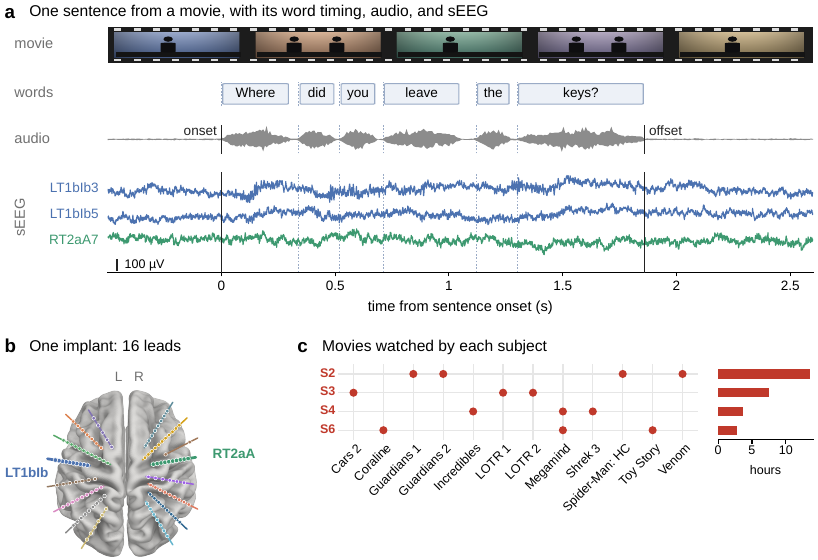}
\caption{Brain Treebank. (a) Illustrative example of a movie sentence with
corresponding audio and sEEG waveforms from three
contacts on two leads.
(b) Sample subject with 16 leads implanted.
(c) Movies watched by each subject and their total viewing time
\citep{wang2024braintreebank}; red marks the subjects and the 13 movie
viewings used in our experiments.}
% Regenerate panel (a) from real data (make_dataset_figure.py --real) before submission.
\label{fig:data}
\end{figure}

\paragraph{Data.}
We use Brain Treebank \citep{wang2024braintreebank}, a public corpus of
stereo-EEG recordings collected from patients with epilepsy while
they watched feature films during clinical monitoring
(Figure~\ref{fig:data}). The corpus provides manually corrected
dialogue transcripts and word-level timing annotations.
We study 13 recordings from four subjects (2, 3, 4, and 6),
with multiple movies per subject. Each retained sentence
of at most 4\,s gives one trial: the sEEG from sentence onset to
1\,s after offset, converted to superlet magnitudes
\citep{moca2021superlets} at 50 frequencies between 1 and 200\,Hz and
20 time bins per second. Contacts are grouped by
electrode lead. Per-recording statistics and
full preprocessing details are given in
Appendix~\ref{app:data}.

\paragraph{Experimental setup.}
We evaluate GLANCE on all 13 recordings from four
participants (Subjects~2, 3, 4, and~6), training a
separate model for each recording. Each recording
is divided into ten contiguous, equal-duration temporal
blocks, with seven assigned to training, one to
validation, and two to testing. Trials within five
seconds on either side of boundaries separating
different partitions are excluded. Transcript identities
shared with training are excluded from held-out
evaluation. Neural normalization and text-embedding
centering are determined using training data only.
We repeat the evaluation across three seeds, using
the same split layouts and evaluation candidates
for models compared within each recording.

We report standard and duration-matched 100-way
retrieval. Standard evaluation uses randomly sampled
held-out distractors; duration-matched evaluation
selects the 99 held-out distractor occurrences nearest
to the query in spoken duration, excluding the
correct transcript identity. Random-ranking references
are 1\% for R@1, 10\% for R@10, and approximately
0.052 for MRR. Unless otherwise stated, results use
the combined global--local score and are reported
as mean $\pm$ SD across three seeds. Additional implementation details are
provided in Appendix~\ref{appendix:experimental_details}.

\paragraph{Baselines.}
We compare GLANCE with SSENSE, BPR, DEEPER, and
BrainMosaic on four recordings, one from each participant:
S2 Spider-Man, S3 Cars~2, S4 Shrek, and S6 Toy Story.
Models use the same blocked splits, candidate sets,
and retrieval metrics within each recording.
SSENSE \citep{liu2025ssense} retrieves sentences from Brain Treebank
sEEG by encoding each electrode separately, averaging the electrode
embeddings, and aligning the result with a frozen CLIP text encoder.
DEEPER and its successor BPR
\citep{mcguire2024deeper,mcguire2025bpr} are dual encoders for passage
retrieval from EEG. BrainMosaic \citep{li2026brainmosaic} predicts
concept words and a sentence embedding from EEG or sEEG; we use its sentence embedding to rank candidate transcripts.
Appendix~\ref{app:baselines} describes the implementations
and adaptations to our retrieval task.

\subsection{Results}
\label{sec:results}

\paragraph{Results across subjects and movies.}
Table~\ref{tab:settings} reports GLANCE's performance across
13 recordings from four participants under temporally blocked
evaluation. Mean combined R@10 exceeds the 10\% random-ranking
reference in every recording under both standard and
duration-matched evaluation. Standard R@10 ranges from
12.1\% to 19.2\%, while duration-matched R@10 ranges from
11.8\% to 17.6\%. Averaging recordings within each participant
and then weighting participants equally gives 15.13\%
standard R@10 and 14.20\% duration-matched R@10.
Performance varies across participants, recordings, and runs.

\begin{table}[h]
\centering
\small
\setlength{\tabcolsep}{3pt}
\caption{GLANCE sentence retrieval under temporally blocked
100-way evaluation, with a separate model trained for each
recording. Values are mean $\pm$ SD across three seeds;
recall is reported in percent. All metrics use the combined
global--local score. M denotes duration-matched evaluation;
unmarked metrics use standard candidates. LOTR denotes
Lord of the Rings.}
\label{tab:settings}
\begin{tabular}{@{}lccccc@{}}
\toprule
Recording & R@1 & R@10 & R@10-M & MRR & MRR-M \\
\midrule
S2 Spider-Man
& $2.3 \pm 0.5$ & $19.0 \pm 1.4$ & $16.7 \pm 0.4$
& $0.084 \pm 0.004$ & $0.078 \pm 0.004$ \\
S2 Venom
& $2.2 \pm 0.7$ & $14.4 \pm 1.5$ & $13.2 \pm 1.7$
& $0.075 \pm 0.004$ & $0.073 \pm 0.005$ \\
S2 Guardians 1
& $3.1 \pm 1.0$ & $18.6 \pm 3.1$ & $17.3 \pm 3.9$
& $0.090 \pm 0.010$ & $0.087 \pm 0.011$ \\
S2 Guardians 2
& $2.4 \pm 0.8$ & $19.2 \pm 4.0$ & $17.6 \pm 3.3$
& $0.086 \pm 0.016$ & $0.078 \pm 0.008$ \\
\midrule
S3 Cars 2
& $2.3 \pm 0.5$ & $15.9 \pm 0.5$ & $14.6 \pm 0.7$
& $0.079 \pm 0.002$ & $0.074 \pm 0.001$ \\
S3 LOTR 1
& $2.3 \pm 1.2$ & $17.7 \pm 2.6$ & $16.9 \pm 2.8$
& $0.084 \pm 0.011$ & $0.082 \pm 0.016$ \\
S3 LOTR 2
& $2.2 \pm 0.4$ & $16.5 \pm 1.0$ & $16.0 \pm 0.8$
& $0.079 \pm 0.007$ & $0.075 \pm 0.010$ \\
\midrule
S4 Shrek
& $0.7 \pm 0.0$ & $12.2 \pm 3.1$ & $11.8 \pm 1.7$
& $0.054 \pm 0.005$ & $0.052 \pm 0.006$ \\
S4 The Incredibles
& $1.3 \pm 0.6$ & $12.1 \pm 1.2$ & $12.2 \pm 1.3$
& $0.061 \pm 0.005$ & $0.058 \pm 0.003$ \\
S4 Megamind
& $1.2 \pm 0.6$ & $13.9 \pm 0.3$ & $12.1 \pm 1.2$
& $0.059 \pm 0.002$ & $0.058 \pm 0.005$ \\
\midrule
S6 Toy Story
& $1.5 \pm 0.7$ & $12.7 \pm 1.0$ & $11.9 \pm 1.0$
& $0.061 \pm 0.009$ & $0.060 \pm 0.009$ \\
S6 Megamind
& $1.5 \pm 0.5$ & $13.8 \pm 0.7$ & $12.2 \pm 1.1$
& $0.061 \pm 0.003$ & $0.060 \pm 0.004$ \\
S6 Coraline
& $0.9 \pm 0.8$ & $13.4 \pm 2.2$ & $14.1 \pm 2.8$
& $0.060 \pm 0.006$ & $0.059 \pm 0.005$ \\
\midrule
Random ranking
& $1.0$ & $10.0$ & $10.0$ & $0.052$ & $0.052$ \\
\bottomrule
\end{tabular}
\end{table}

\paragraph{Fixed-duration neural input.}
We extended the comparison with SSENSE and BPR, two of the stronger
baselines on Spider-Man (Subject~2) and Cars~2, to test how the models
perform when trained and evaluated on neural windows of identical
duration. For each sentence, we retained only the first 1.37\,s of
neural activity after onset. We excluded trials with overlapping
neural windows and trials with less than 1.37\,s of available data.
We then retrained GLANCE, SSENSE, and BPR on these fixed-length
windows and selected checkpoints by validation R@10.

Under standard 100-way evaluation, GLANCE achieved the highest mean
R@10 of the three models on both recordings (Table~\ref{tab:fixed_input}).
Mean R@10 reached 17.6\% on Spider-Man and 15.0\% on Cars~2,
exceeding the 10\% random-ranking reference in both cases. Thus,
variation in neural-window length alone cannot explain retrieval
performance on these two recordings.

\begin{table}[t]
\centering
\small
\caption{Standard 100-way retrieval after retraining with fixed
1.37\,s neural windows. Values are mean $\pm$ SD across three
temporally blocked splits. Random ranking gives an expected R@10
of 10\% and an MRR of approximately 0.052.}
\label{tab:fixed_input}
\begin{tabular}{@{}llcc@{}}
\toprule
Recording & Model & R@10 (\%) & MRR \\
\midrule
S2 Spider-Man & GLANCE & $17.6 \pm 2.1$ & $0.082 \pm 0.004$ \\
              & SSENSE & $12.7 \pm 1.1$ & $0.061 \pm 0.006$ \\
              & BPR    & $15.5 \pm 1.3$ & $0.075 \pm 0.002$ \\
\midrule
S3 Cars~2     & GLANCE & $15.0 \pm 1.2$ & $0.072 \pm 0.008$ \\
              & SSENSE & $12.8 \pm 2.7$ & $0.062 \pm 0.009$ \\
              & BPR    & $14.3 \pm 3.7$ & $0.072 \pm 0.016$ \\
\bottomrule
\end{tabular}
\end{table}

\paragraph{Movie-position control.}

To assess whether temporal position within a movie provides
retrieval-relevant information independently of neural activity,
we fit a ridge-regression model using sentence position within
the movie as its only input. We evaluate the model on
Subject~2's four recordings using the same temporally blocked
standard 100-way retrieval protocol.

The position-only model achieves R@10 values of 10.4\%,
9.6\%, 8.4\%, and 10.7\% on Spider-Man, Venom,
Guardians of the Galaxy, and Guardians of the Galaxy
Vol.~2, respectively. Performance remains close to the
10\% random-ranking reference across all four recordings,
suggesting that movie position alone provides limited
information for sentence retrieval under this protocol.

\paragraph{Comparison with prior models.}
Table~\ref{tab:baselines} compares GLANCE with SSENSE, BPR,
DEEPER, and BrainMosaic on four recordings, one from each
participant, using identical blocked splits and evaluation
candidates within each recording. Under duration-matched
evaluation, GLANCE achieves the highest mean R@10 and MRR
on three of the four recordings: Spider-Man, Cars~2,
and Toy Story.

\paragraph{Ablation.}
We retrain variants without the local pathway or temporal
masking on four recordings, one from each participant
(Table~\ref{tab:ablation}).
Full GLANCE improves mean standard R@10 over No Local
in all four recordings, by 0.1--1.6 percentage points
(approximately 1.0 point on average).

To assess the contribution of the local pathway, we compare
Full GLANCE against No Local using two-sided paired $t$-tests
across participants. For each metric, we average the unrounded
results across the three seeds within each recording, yielding
four participant-level paired observations ($n=4$).
Full GLANCE achieves significantly higher R@1, MRR, and
duration-matched MRR ($p=0.015$, $0.009$, and $0.002$,
respectively; unadjusted), while differences in standard
and duration-matched R@10 do not reach the 0.05
significance threshold.

Full GLANCE also achieves higher mean duration-matched
R@10 and MRR than No Masking across all four recordings.
Together, these results support the complementary
contributions of local neural--text alignment and
masked-view training to sentence retrieval, although
their effects vary across metrics and recordings.

\begin{table}[t]
\centering
\small
\setlength{\tabcolsep}{6pt}
\renewcommand{\arraystretch}{1.1}
\caption{Baseline comparisons under temporally blocked
100-way retrieval. Values are mean $\pm$ SD across three
seeds, with R@10 reported in percent. All models use
identical splits and evaluation candidates within each
recording. Bold indicates the highest mean for each
recording and metric.}
\label{tab:baselines}
\begin{tabular}{@{}p{3.0cm}lcccc@{}}
\toprule
& & \multicolumn{2}{c}{Standard retrieval}
  & \multicolumn{2}{c}{Duration-matched retrieval} \\
\cmidrule(lr){3-4}\cmidrule(l){5-6}
Recording & Model & R@10 & MRR & R@10 & MRR \\
\midrule

\multirow{5}{*}{S2 -- Spider-Man}
& BrainMosaic
& $15.4\,{\scriptstyle\pm 1.9}$
& $0.069\,{\scriptstyle\pm 0.010}$
& $11.8\,{\scriptstyle\pm 2.2}$
& $0.057\,{\scriptstyle\pm 0.003}$ \\

& BPR
& $17.3\,{\scriptstyle\pm 1.1}$
& $0.076\,{\scriptstyle\pm 0.002}$
& $15.9\,{\scriptstyle\pm 1.3}$
& $0.072\,{\scriptstyle\pm 0.005}$ \\

& DEEPER
& $14.6\,{\scriptstyle\pm 1.8}$
& $0.073\,{\scriptstyle\pm 0.004}$
& $14.9\,{\scriptstyle\pm 0.8}$
& $0.074\,{\scriptstyle\pm 0.005}$ \\

& SSENSE
& $18.4\,{\scriptstyle\pm 2.2}$
& $\mathbf{0.086}\,{\scriptstyle\pm 0.004}$
& $13.1\,{\scriptstyle\pm 1.6}$
& $0.065\,{\scriptstyle\pm 0.008}$ \\

& \textbf{GLANCE}
& $\mathbf{19.0}\,{\scriptstyle\pm 1.4}$
& $0.084\,{\scriptstyle\pm 0.004}$
& $\mathbf{16.7}\,{\scriptstyle\pm 0.4}$
& $\mathbf{0.078}\,{\scriptstyle\pm 0.004}$ \\

\midrule

\multirow{5}{*}{S3 -- Cars 2}
& BrainMosaic
& $15.2\,{\scriptstyle\pm 3.1}$
& $0.074\,{\scriptstyle\pm 0.004}$
& $10.0\,{\scriptstyle\pm 1.4}$
& $0.059\,{\scriptstyle\pm 0.003}$ \\

& BPR
& $15.1\,{\scriptstyle\pm 1.4}$
& $0.077\,{\scriptstyle\pm 0.003}$
& $14.2\,{\scriptstyle\pm 1.6}$
& $0.073\,{\scriptstyle\pm 0.001}$ \\

& DEEPER
& $15.0\,{\scriptstyle\pm 0.2}$
& $0.071\,{\scriptstyle\pm 0.006}$
& $14.4\,{\scriptstyle\pm 0.9}$
& $0.069\,{\scriptstyle\pm 0.005}$ \\

& SSENSE
& $\mathbf{19.4}\,{\scriptstyle\pm 2.0}$
& $\mathbf{0.090}\,{\scriptstyle\pm 0.005}$
& $13.7\,{\scriptstyle\pm 0.6}$
& $0.067\,{\scriptstyle\pm 0.007}$ \\

& \textbf{GLANCE}
& $15.9\,{\scriptstyle\pm 0.5}$
& $0.079\,{\scriptstyle\pm 0.002}$
& $\mathbf{14.6}\,{\scriptstyle\pm 0.7}$
& $\mathbf{0.074}\,{\scriptstyle\pm 0.001}$ \\

\midrule

\multirow{5}{*}{S4 -- Shrek}
& BrainMosaic
& $11.2\,{\scriptstyle\pm 1.9}$
& $0.063\,{\scriptstyle\pm 0.006}$
& $10.3\,{\scriptstyle\pm 0.8}$
& $0.059\,{\scriptstyle\pm 0.003}$ \\

& BPR
& $10.1\,{\scriptstyle\pm 1.0}$
& $0.055\,{\scriptstyle\pm 0.004}$
& $8.9\,{\scriptstyle\pm 0.9}$
& $0.053\,{\scriptstyle\pm 0.000}$ \\

& DEEPER
& $10.4\,{\scriptstyle\pm 0.3}$
& $0.059\,{\scriptstyle\pm 0.010}$
& $10.3\,{\scriptstyle\pm 0.8}$
& $0.056\,{\scriptstyle\pm 0.014}$ \\

& SSENSE
& $\mathbf{16.0}\,{\scriptstyle\pm 5.2}$
& $\mathbf{0.081}\,{\scriptstyle\pm 0.016}$
& $\mathbf{12.0}\,{\scriptstyle\pm 3.5}$
& $\mathbf{0.066}\,{\scriptstyle\pm 0.013}$ \\

& \textbf{GLANCE}
& $12.2\,{\scriptstyle\pm 3.1}$
& $0.054\,{\scriptstyle\pm 0.005}$
& $11.8\,{\scriptstyle\pm 1.7}$
& $0.052\,{\scriptstyle\pm 0.006}$ \\

\midrule

\multirow{5}{*}{S6 -- Toy Story}
& BrainMosaic
& $12.5\,{\scriptstyle\pm 2.0}$
& $0.061\,{\scriptstyle\pm 0.011}$
& $10.9\,{\scriptstyle\pm 3.3}$
& $0.053\,{\scriptstyle\pm 0.012}$ \\

& BPR
& $10.8\,{\scriptstyle\pm 1.8}$
& $0.051\,{\scriptstyle\pm 0.011}$
& $8.7\,{\scriptstyle\pm 2.2}$
& $0.046\,{\scriptstyle\pm 0.011}$ \\

& DEEPER
& $7.9\,{\scriptstyle\pm 1.5}$
& $0.049\,{\scriptstyle\pm 0.003}$
& $8.1\,{\scriptstyle\pm 0.9}$
& $0.052\,{\scriptstyle\pm 0.003}$ \\

& SSENSE
& $\mathbf{14.3}\,{\scriptstyle\pm 1.3}$
& $\mathbf{0.070}\,{\scriptstyle\pm 0.009}$
& $11.3\,{\scriptstyle\pm 1.3}$
& $0.058\,{\scriptstyle\pm 0.009}$ \\

& \textbf{GLANCE}
& $12.7\,{\scriptstyle\pm 1.0}$
& $0.061\,{\scriptstyle\pm 0.009}$
& $\mathbf{11.9}\,{\scriptstyle\pm 1.0}$
& $\mathbf{0.060}\,{\scriptstyle\pm 0.009}$ \\

\bottomrule
\end{tabular}
\end{table}

\paragraph{Effect of the pretrained text encoder.}
The evaluated models employ different pretrained text
representations. To examine the role of these representations
in the baseline comparisons, we retrain two of the stronger
baselines, BPR and SSENSE, using the same EmbeddingGemma
representations employed by GLANCE. This allows us to assess
whether the competing models benefit from using a common
text encoder. On both Spider-Man and Cars~2, BPR and SSENSE
achieve higher mean standard R@10 with their original text
encoders than with EmbeddingGemma
(Appendix Table~\ref{tab:text_encoder_comparison}).
These findings suggest that the choice of EmbeddingGemma
does not confer a uniform advantage across retrieval
architectures.

\begin{table}[t]
\centering
\small
\setlength{\tabcolsep}{4.5pt}
\renewcommand{\arraystretch}{1.1}
\caption{Retrained ablations under temporally blocked
100-way retrieval. Values are mean $\pm$ SD across three
seeds, with recall reported in percent. All conditions
use identical splits and evaluation candidates within
each recording. Bold indicates the highest mean for each
recording and metric.}
\label{tab:ablation}
\begin{tabular}{@{}p{2.2cm}lccccc@{}}
\toprule
& & \multicolumn{3}{c}{Standard retrieval}
  & \multicolumn{2}{c}{Duration-matched retrieval} \\
\cmidrule(lr){3-5}\cmidrule(l){6-7}
Recording & Model & R@1 & R@10 & MRR & R@10 & MRR \\
\midrule

\multirow{3}{*}{S2 -- Spider-Man}
& No Local
& $2.2\,{\scriptstyle\pm 1.1}$
& $17.4\,{\scriptstyle\pm 1.3}$
& $0.082\,{\scriptstyle\pm 0.013}$
& $15.6\,{\scriptstyle\pm 0.6}$
& $0.073\,{\scriptstyle\pm 0.011}$ \\

& No Masking
& $\mathbf{2.3}\,{\scriptstyle\pm 0.1}$
& $17.7\,{\scriptstyle\pm 1.8}$
& $0.082\,{\scriptstyle\pm 0.003}$
& $16.5\,{\scriptstyle\pm 1.4}$
& $0.076\,{\scriptstyle\pm 0.004}$ \\

& \textbf{GLANCE}
& $\mathbf{2.3}\,{\scriptstyle\pm 0.5}$
& $\mathbf{19.0}\,{\scriptstyle\pm 1.4}$
& $\mathbf{0.084}\,{\scriptstyle\pm 0.004}$
& $\mathbf{16.7}\,{\scriptstyle\pm 0.4}$
& $\mathbf{0.078}\,{\scriptstyle\pm 0.004}$ \\

\midrule

\multirow{3}{*}{S3 -- Cars 2}
& No Local
& $2.1\,{\scriptstyle\pm 0.3}$
& $15.8\,{\scriptstyle\pm 0.8}$
& $0.075\,{\scriptstyle\pm 0.003}$
& $14.5\,{\scriptstyle\pm 0.9}$
& $0.068\,{\scriptstyle\pm 0.004}$ \\

& No Masking
& $\mathbf{2.4}\,{\scriptstyle\pm 1.1}$
& $\mathbf{16.5}\,{\scriptstyle\pm 2.4}$
& $\mathbf{0.080}\,{\scriptstyle\pm 0.010}$
& $13.7\,{\scriptstyle\pm 1.6}$
& $0.072\,{\scriptstyle\pm 0.009}$ \\

& \textbf{GLANCE}
& $2.3\,{\scriptstyle\pm 0.5}$
& $15.9\,{\scriptstyle\pm 0.5}$
& $0.079\,{\scriptstyle\pm 0.002}$
& $\mathbf{14.6}\,{\scriptstyle\pm 0.7}$
& $\mathbf{0.074}\,{\scriptstyle\pm 0.001}$ \\

\midrule

\multirow{3}{*}{S4 -- Shrek}
& No Local
& $0.3\,{\scriptstyle\pm 0.3}$
& $10.7\,{\scriptstyle\pm 2.0}$
& $0.048\,{\scriptstyle\pm 0.006}$
& $10.5\,{\scriptstyle\pm 1.8}$
& $0.049\,{\scriptstyle\pm 0.008}$ \\

& No Masking
& $0.4\,{\scriptstyle\pm 0.1}$
& $11.0\,{\scriptstyle\pm 0.8}$
& $0.051\,{\scriptstyle\pm 0.002}$
& $10.0\,{\scriptstyle\pm 1.3}$
& $0.049\,{\scriptstyle\pm 0.004}$ \\

& \textbf{GLANCE}
& $\mathbf{0.7}\,{\scriptstyle\pm 0.0}$
& $\mathbf{12.2}\,{\scriptstyle\pm 3.1}$
& $\mathbf{0.054}\,{\scriptstyle\pm 0.005}$
& $\mathbf{11.8}\,{\scriptstyle\pm 1.7}$
& $\mathbf{0.052}\,{\scriptstyle\pm 0.006}$ \\

\midrule

\multirow{3}{*}{S6 -- Toy Story}
& No Local
& $1.1\,{\scriptstyle\pm 0.9}$
& $11.8\,{\scriptstyle\pm 1.2}$
& $0.057\,{\scriptstyle\pm 0.008}$
& $\mathbf{12.4}\,{\scriptstyle\pm 1.2}$
& $0.054\,{\scriptstyle\pm 0.007}$ \\

& No Masking
& $1.0\,{\scriptstyle\pm 0.7}$
& $11.1\,{\scriptstyle\pm 2.3}$
& $0.054\,{\scriptstyle\pm 0.012}$
& $9.7\,{\scriptstyle\pm 1.5}$
& $0.052\,{\scriptstyle\pm 0.011}$ \\

& \textbf{GLANCE}
& $\mathbf{1.5}\,{\scriptstyle\pm 0.7}$
& $\mathbf{12.7}\,{\scriptstyle\pm 1.0}$
& $\mathbf{0.061}\,{\scriptstyle\pm 0.009}$
& $11.9\,{\scriptstyle\pm 1.0}$
& $\mathbf{0.060}\,{\scriptstyle\pm 0.009}$ \\

\bottomrule
\end{tabular}
\end{table}

\subsection{Within-participant transfer across movies}
\label{sec:cross_movie}

To test whether the learned neural--text alignment transfers to a new
movie, we held out each of the 13 recordings in turn and trained GLANCE
on the other movies viewed by the same participant. We excluded from
source training any transcript identity that appeared in the target
movie's test partition. Target-movie neural data were used only for
recording-specific normalization, without paired target-movie examples
during training. We compared this model with GLANCE trained on the
target movie's own training partition, evaluating both models on the
same temporally blocked target test partition under standard and
duration-matched 100-way retrieval.

For Subjects~2 and~3, cross-movie retrieval exceeded the 10\%
random-ranking reference on every held-out movie under both standard
and duration-matched evaluation, based on mean R@10 across seeds.
Averaged across movies, standard R@10 was 19.4\% for Subject~2 and
16.7\% for Subject~3 when training on other movies, compared with
17.8\% and 16.7\%, respectively, when training on the target movie.
For Subjects~4 and~6, mean R@10 exceeded the reference on three of
six held-out recordings under both protocols. These results indicate
that neural--transcript pairs from a participant's other movies can
support retrieval on a new film, with the consistency of transfer
varying across participants. Appendix Table~\ref{tab:cross_movie_transfer}
reports the results for each recording.

\paragraph{Cross-movie training with target-movie supervision.}
We next investigated whether training on a participant's other movies
could improve retrieval when paired neural--transcript examples from
the target movie were also available. For each target recording, we
evaluated three training strategies on the same held-out test
partition. Target-only training used the target movie's training
partition. Pooled training combined that partition with recordings
from the participant's other movies. In the third strategy, we
pretrained on the other movies and then fine-tuned on the target
movie's training partition.

For Subject~2, pooled training increased mean standard R@10 across
movies from 17.8\% with target-only training to 20.9\%. For Subject~3,
pretraining followed by fine-tuning increased mean standard R@10 from
16.7\% to 19.2\% and yielded higher mean R@10 than target-only training
on all three movies under both standard and duration-matched evaluation.
For Subject~4, pretraining followed by fine-tuning yielded the highest
mean R@10 on \emph{Shrek} under both protocols, while target-only
training performed best on the other two movies. For Subject~6,
target-only training yielded the highest mean R@10 on all three movies
under both protocols. The benefit of training on additional movies
therefore varied across participants and target films
(Appendix Tables~\ref{tab:cross_movie_pooled}
and~\ref{tab:cross_movie_finetuning}).

\section{Discussion}

This work introduces GLANCE, a global--local neural--text
alignment framework for sentence retrieval from intracranial
activity during naturalistic movie viewing. With training and
test windows separated in time, participant-averaged R@10
reached 15.13\% in the standard evaluation and 14.20\% when
distractors were matched on spoken duration. Mean R@10 exceeded
the 10\% random-ranking reference in all 13 recordings under
both protocols. GLANCE achieved the highest mean duration-matched
R@10 and MRR on three of the four baseline recordings. Retrieval also
remained above chance on both recordings tested with fixed-length
neural windows, demonstrating that variation in input duration
is not necessary for above-chance retrieval in these recordings.

Contextual word matching complemented whole-sentence alignment.
Removing the local pathway reduced mean standard R@10 on all four
ablation recordings, by about one percentage point on average.
Paired statistical comparisons further supported its
contribution to R@1, MRR, and duration-matched MRR. The local
pathway uses contextual word embeddings to refine candidate
transcript rankings without requiring word-onset annotations.
Its contribution to sentence retrieval does not necessarily
imply precise temporal localization of individual words.
Interpretability methods developed for language models, such as sparse
  autoencoders \citep{cunningham2024sparse} and sparse-autoencoder circuit
  analysis \citep{saadatinia2026circuitsteer}, could help identify which
  features of the learned neural--text space drive retrieval.
  
Within-participant transfer was consistent across held-out movies
for two participants and more variable for the other two. For
some participants, training on additional films also improved
retrieval when paired examples from the target film were
available. These findings suggest that neural--text alignment
learned from one set of movies can generalize to other movies
viewed by the same participant.

Naturalistic movie viewing places each utterance in the context
of a speaker, a scene, and an unfolding narrative. Although
GLANCE receives only neural activity and candidate transcript
representations, the recorded neural responses may reflect both
linguistic and accompanying audiovisual information. Future work
incorporating aligned acoustic and visual representations could
help characterize their respective contributions to sentence
retrieval.

The present task assumes known sentence boundaries and a
predefined set of candidate transcripts. Extending the framework
to continuous neural recordings would allow sentence localization
to be investigated alongside transcript ranking. Generalization
across participants represents another direction for future work,
given the variability in electrode placement, contact counts,
and anatomical coverage across individuals.

Overall, our findings support the integration of whole-sentence
neural representations and contextual word matching for sentence
retrieval from intracranial activity, without requiring explicit
temporal alignment between individual words and neural responses.

\bibliography{refs}
\bibliographystyle{unsrtnat}
\appendix

\section{Dataset details}
\label{app:data}

We describe the Brain Treebank data \citep{wang2024braintreebank}
used in our experiments, together with our preprocessing,
sample construction, and data splits.

\subsection{Brain Treebank recordings}

\paragraph{Participants.}
We use 13 participant--movie recordings from Subjects~2, 3, 4,
and~6 of Brain Treebank, comprising one male and three female
participants aged 9--18 years. These participants were patients
with epilepsy at Boston Children's Hospital who underwent
depth-electrode implantation for clinical seizure localization.
Electrode type, number, and placement were determined solely by
clinical needs. The original data collection was approved by the
Boston Children's Hospital/Harvard institutional review board
and conducted with informed consent; the released recordings
are anonymized.

\paragraph{Stimuli and viewing.}
Our evaluation includes four movies for Subject~2 and three each
for Subjects~3, 4, and~6. Participants chose which movies to watch.
Movies were re-encoded at 23.976 frames per second and presented
using a custom MATLAB player on a 15.4-inch laptop positioned
60--100\,cm from the participant. Participants could adjust the
volume and pause playback; the experimenter also paused the movie
during interruptions or when the participant became distracted.
Participants did not speak during viewing and heard no speech
other than the movie dialogue.

\paragraph{Acquisition and synchronization.}
Each depth probe (Ad-Tech) carries 6 to 16 contacts, 0.8\,mm in diameter and
2\,mm long, spaced 1.5\,mm apart, recording intracranial field potentials.
Subjects had 12 to 18 probes and 106 to 246 contacts. Signals were recorded
with XLTEK and BioLogic hardware at 2{,}048\,Hz, and data recorded during or
right after seizures were discarded. During the movie, a trigger box sent a
15-ms, 80-mV pulse to a separate recording channel every 100\,ms, logged with
both wall-clock and movie time; bursts of 10, 8, 9, and 11 pulses marked
movie start, pause, resume, and end. An automated tool used these triggers to
align movie and neural data.

\paragraph{Annotations and localization.}
Transcripts of each movie's audio were corrected by hand. Word onsets were
annotated manually on spectrograms of the audio track, word offsets were
corrected, and every sentence was parsed into Universal Dependencies with
manual correction of part-of-speech tags and dependency relations. Speaker
identity and scene labels were also annotated. Contacts were localized by
co-registering post-operative imaging to the pre-operative MRI and assigned to
Desikan--Killiany regions. The release flags contacts with long periods of
static signal as corrupted (114 contacts in total). Brain Treebank is released
under CC BY 4.0.

\subsection{Preprocessing}
\label{app:preproc}

Each subject--movie recording is processed on its own.

\paragraph{Contacts.}
We exclude contacts flagged as corrupted in the release and contacts that stay
noisy after filtering. Contacts are grouped by lead using the electrode labels
and localization files of the release. Table~\ref{tab:leads} lists the leads
of each Subject.

\paragraph{Signal.}
Starting from the 2{,}048-Hz recordings, we remove line noise with zero-phase
notch filters at the 60-Hz harmonics from 60 to 480\,Hz, apply zero-phase
Butterworth high-pass (1\,Hz) and low-pass (500\,Hz) filters, and downsample
by two to 1{,}024\,Hz. At each time point we then estimate a common signal for
each lead as the median over its valid contacts and subtract it from each of
those contacts; corrupted contacts do not enter the median.

\paragraph{Sentences and time--frequency features.}
We drop sentences longer than 4\,s. For each remaining sentence we extract an
8.5-s window from 1.5\,s before to 7\,s after sentence onset and compute
adaptive superlet magnitudes \citep{moca2021superlets} over it, with 50
linearly spaced frequencies from 1 to 200\,Hz, orders from 2 to 12, and
a base of 3 cycles, using zero extension at the window edges. The magnitudes
are downsampled in time by 50, to approximately 20.5\,Hz, and stored as 32-bit floats.

\paragraph{Model window.}
We crop the time--frequency map from sentence onset to 1\,s after sentence
offset. Since sentences are at most 4\,s long, the crop is at most 5\,s, and we
right-pad it with zeros to a fixed 5-s grid of 103 bins. A binary mask marks
the valid bins. Each sample is therefore a $C \times 50 \times 103$ tensor
with a 103-bin mask.

\paragraph{Normalization.}
For each split, we estimate a mean and a standard deviation for every
contact--frequency pair from the valid bins of the training sentences only,
with a floor of $10^{-6}$ on the variance, and apply them unchanged to the
training, validation, and test sets. Padded bins stay at zero.

\subsection{Recordings used and lead structure}

Table~\ref{tab:recordings} summarizes the 13 participant--movie
recordings, including sentence exclusions, retained samples,
and lead counts. Table~\ref{tab:leads} lists the
lead labels by participant and hemisphere. Retained contacts
are grouped by lead, with each group processed by a separate
bidirectional GRU. The number of retained contacts varies
across recordings.

\begin{table}[h]
\centering
\small
\setlength{\tabcolsep}{3.5pt}
\caption{The 13 recordings used in our experiments, from transcribed
sentences to model samples. Sentences in the movie are from Brain
Treebank; the other columns are after our preprocessing.}
\label{tab:recordings}
\begin{tabular}{llccccc}
\toprule
Subj. & Movie & Sentences & Over 4\,s & Other & Samples & Leads \\
\midrule
\multirow{4}{*}{2} & Spider-Man: Homecoming  & 2{,}196 & 78  & 14  & 2{,}104 & 16 \\
                   & Venom                   & 1{,}379 & 93  & 49  & 1{,}237 & 16 \\
                   & Guardians of the Galaxy & 1{,}174 & 141 & 110 & 923     & 16 \\
                   & Guardians Vol.~2        & 1{,}290 & 177 & 35  & 1{,}078 & 16 \\
\midrule
\multirow{3}{*}{3} & Cars 2                  & 2{,}051 & 100 & 1   & 1{,}950 & 12 \\
                   & Lord of the Rings 1     & 1{,}515 & 264 & 318 & 933     & 12 \\
                   & Lord of the Rings 2     & 1{,}717 & 281 & 3   & 1{,}433 & 12 \\
\midrule
\multirow{3}{*}{4} & Shrek the Third         & 1{,}064 & 146 & 3   & 915     & 15 \\
                   & The Incredibles         & 1{,}516 & 128 & 372 & 1{,}016 & 15 \\
                   & Megamind                & 1{,}472 & 135 & 9   & 1{,}328 & 15 \\
\midrule
\multirow{3}{*}{6} & Coraline                & 998     & 83  & 443 & 472     & 12 \\
                   & Megamind                & 1{,}472 & 135 & 653 & 684     & 12 \\
                   & Toy Story               & 1{,}320 & 52  & 5   & 1{,}263 & 12 \\
\bottomrule
\end{tabular}
\end{table}

\begin{table}[t]
\centering
\small
\setlength{\tabcolsep}{3.5pt}
\renewcommand{\arraystretch}{1.15}
\caption{Leads of Subjects~2, 3, 4, and~6, grouped by
hemisphere. Labels follow the Brain Treebank release.}

\label{tab:leads}
\begin{tabular}{@{}llp{0.70\linewidth}@{}}
\toprule
Subject & Hemisphere & Leads \\
\midrule
2 & Left
& LT1bIb, LT1c, LT2aA, LT2b, LT3a, LT3bHa, LT3cHb, LT3d \\
\addlinespace
2 & Right
& RT1aIa, RT1bIb, RT1c, RT2aA, RT2b, RT2c, RT3aHa, RT3bHb \\
\midrule
3 & Left
& F2Ia, F3c, F3b, F3aOF, F3d, T1aIc, P2a, T1b,
T1cIe, P2b, O1aIb, O1bId \\
\midrule
4 & Left
& LF1aCaOF, LF1bCb, LF1cCc, LF3aOFa, LF3bIa, LF3cIc,
LT1aIb, LT1bId, LT1cCd, LT2aA, LT2bHb, LT3Ha \\
\addlinespace
4 & Right
& RF1aCaOF, RF1bCb, RF1cCc \\
\midrule
6 & Left
& F3aOFa, F3bOFb, F3cOFc, T2A, T1Id, F2aCa, F2c,
F2dCb, F3dIb, P2Ie, F2bIa, F2eIc \\
\bottomrule
\end{tabular}
\end{table}

\subsection{Language targets and word timing}

Each sentence is encoded with frozen EmbeddingGemma
(\texttt{google/embeddinggemma-300m})
\citep{embeddinggemma2025}, using the sentence-similarity
prompt ``\texttt{task: sentence similarity | query:}''
followed by the transcript. This produces one
$\ell_2$-normalized, 768-dimensional vector per sentence.
For each split, we subtract the mean of the training-sentence
embeddings from all sentence embeddings and renormalize them.
Contextual word embeddings are extracted using the same encoder. Padded word positions are masked and excluded from local-score
aggregation.

Sentence identities are defined by Unicode NFC normalization
and whitespace collapsing, with case and punctuation preserved.
During training, all examples in a minibatch with the same
identity are treated as positives in both directions of the
contrastive loss.

For analysis, the current word-target pipeline uses lexical-word
masks only and does not retain or use released word onset or offset
timestamps. These lexical-word masks are not used to supervise
GLANCE's local matching or prescribe word-to-time assignments.

\subsection{Splits and evaluation}

Because sentences occur in a continuous movie recording, nearby
sentences can share scene context, and their neural analysis windows
can overlap when one sentence follows another closely. We therefore
use temporally blocked splits to reduce dependence between partitions
and impose a buffer at partition boundaries to prevent training and
test windows from sharing neural samples.

For each recording and each of three seeds, we divide the movie into
ten contiguous blocks of equal duration and assign seven blocks to
training, one to validation, and two to testing. At each boundary
between different partitions, we exclude neural windows that fall
within five seconds on either side of the boundary. This leaves at
least ten seconds between retained windows from adjacent partitions,
including the one-second post-offset extension. We exclude from
validation and test evaluation any trial whose normalized transcript
identity also occurs in training. For within-movie training, normalization statistics and embedding means are computed from the training split only.

We evaluate each test query under two 100-way candidate protocols.
In standard retrieval, the candidate set contains the correct
transcript and 99 distractors sampled at random from the held-out
test partition. In duration-matched retrieval, we exclude occurrences
with the correct transcript identity and select the 99 remaining
test occurrences closest to the query in spoken sentence duration.
These distractors and the correct transcript form the candidate set.
Within each recording, all compared models, including baselines and
ablation variants, use the same splits and candidate sets.

Global, local, and combined scores are evaluated using the same
candidate sets and the trained sentence adapter and word projection,
as applicable. Candidates are ranked by descending score.
Recall@K is the fraction of query--candidate-set pairs in which
the correct transcript ranks among the top $K$.
Mean reciprocal rank averages the reciprocal of its rank over
the same pairs.

% For each recording and each of three seeds, trials are randomly
% partitioned into 70\% training, 10\% validation, and 20\% test,
% with all occurrences of the same transcript identity assigned
% to the same split. The exception is Subject~6 watching
% Coraline, where limited data required a 50/25/25 split to
% retain enough distinct test identities for 100-way retrieval. Normalization statistics and embedding means
% are computed from the training split only. For GLANCE, we select
% the checkpoint with the highest validation R@10 of the combined
% score. Each test query is evaluated against 30 candidate sets
% generated with fixed seeds, each containing its correct transcript
% identity and 99 distinct distractor identities sampled from the
% test split. Within each recording, all compared models, including
% baselines and ablation variants, use the same splits and
% candidate sets.

% Global, local, and combined scores are evaluated using the same
% candidate sets and the trained sentence adapter and word
% projection, as applicable. Candidates are ranked by descending
% score. Recall@K is the fraction of query--candidate-set pairs
% in which the correct transcript ranks among the top $K$;
% mean reciprocal rank averages the reciprocal of its rank
% over the same pairs.

% Place after Appendix B (Dataset details). Keep the signal preprocessing,
% neural-window construction, and normalization in Appendix B.3.
\section{Additional methodological details}
\label{app:methoddetails}

This section supplements the model and objective in Section~\ref{sec:methods}. Signal preprocessing, window construction, and train-split normalization are described in Appendix~\ref{app:preproc}; the notation below follows the main Methods.

\subsection{Lead inputs and variable-length windows}

Contacts are grouped by the lead labels and ordered by contact number. At each recorded time bin, the channel--frequency features of lead $\ell$ form one vector of length $C_\ell F$, where $C_\ell$ is the number of retained contacts on that lead. Each lead has a separate bidirectional GRU with 128 hidden units in each direction. A learned lead embedding is added to each 256-dimensional GRU output before spatial attention. The number of leads and contacts per lead follow each recording's retained channels; lead-specific parameters are learned for that recording.

The preprocessing in Appendix~\ref{app:preproc} pads the model input to a common duration. We retain the observed length of each window and use packed GRU sequences so that padding is not processed as recorded activity. The spatial [CLS] output is set to zero at padded bins; these bins are masked as keys and values in the global temporal Transformer and excluded from local score pooling. Artificial masking during training does not alter which bins are observed.

\subsection{Neural and transcript encoders}

The spatial Transformer has one layer, four attention heads, a 512-dimensional feed-forward sublayer, and a learned spatial [CLS] token. Applied across leads independently at each time bin, its [CLS] output is $\mathbf{u}_{i,t}\in\mathbb{R}^{256}$. The global branch prepends a separate learned temporal [CLS] token to $\mathbf{U}_i$, adds learned positional embeddings, and applies two temporal Transformer layers with eight heads and 1,024-dimensional feed-forward sublayers. A linear map projects the temporal [CLS] output from 256 to 768 dimensions to form the normalized $\mathbf{b}_i$. Both Transformers use dropout of 0.1.

The local branch takes $\mathbf{U}_i$ directly. Its temporal convolution has kernel width five, maps 256 to 128 channels, and uses two-bin padding on each side to preserve the time axis. GELU and a bias-free $128\!\to\!128$ linear map yield normalized $\mathbf{p}_{i,t}$. A separate bias-free $768\!\to\!128$ linear map produces normalized contextual word vectors $\mathbf{w}_{j,k}$. Padded word positions are excluded when averaging over candidate words.

Frozen EmbeddingGemma provides cached, centered 768-dimensional sentence and contextual word features, as described in Appendix~\ref{app:data}. For a centered sentence feature $\mathbf{y}_j$, the trainable residual adapter computes $\mathbf{z}_j=\operatorname{norm}(\mathbf{y}_j)$ and $\widetilde{\mathbf{y}}_j=\operatorname{norm}\!\left(\mathbf{z}_j+0.05\,f_{64}(\mathbf{z}_j)\right)$, where $f_{64}$ is a $768\!\to\!64$ linear layer, GELU, and a $64\!\to\!768$ linear layer. The final layer's weights and bias are initialized to zero, so the adapter initially returns $\mathbf{z}_j$.

\subsection{Masked-view training and optimization}

Each training example has a full view and a second view encoded by the same network. In the second view, temporal masking is applied with probability 0.5. When applied, it covers one contiguous block of four observed bins. The start is sampled uniformly from valid start positions. At the selected bins, each lead's entire channel--frequency input is replaced by its own learned mask vector before the GRU. All leads share the selected time positions. The second view still passes through the global branch when no artificial mask is selected.

The full view contributes symmetric multi-positive InfoNCE using the combined score; the second contributes symmetric multi-positive InfoNCE using its global score only. The normalized full-view brain vector is detached within the cosine-consistency term, but remains trainable through the full-view retrieval loss. The full-view retrieval, second-view retrieval, and consistency weights are $0.5$, $0.5$, and $0.1$. Retrieval temperature is $0.07$, local log-mean-exp temperature is $0.10$, and the local score coefficient is $\lambda=0.70$.

All active neural modules start from random initialization; the sentence adapter starts in the identity configuration above. We train jointly with batch size 64 and AdamW (weight decay $0.01$). Gradients of the trainable brain network and sentence adapter are clipped separately to norm 1.0. Evaluation uses unmasked windows.

\section{Implementation details}
\label{appendix:experimental_details}

Table~\ref{tab:hparams} lists the settings used for every recording. The only
part that changes across recordings is the number of leads and the number of
contacts on each, which set the number and input size of the lead GRUs.

\begin{table}[h]
\centering
\small
\caption{Model and training settings shared across recordings.}
\label{tab:hparams}
\begin{tabular}{ll}
\toprule
Component & Setting \\
\midrule
Lead encoder      & one bidirectional GRU per lead, 128 units per direction ($d=256$) \\
                  & input: contacts on the lead $\times$ 50 frequencies per time bin \\
Spatial Transformer & 1 layer, 4 heads, feed-forward 512, dropout 0.1, learned summary token \\
Temporal Transformer & 2 layers, 8 heads, feed-forward 1024, dropout 0.1, \\
                  & learned summary token and positional embeddings; linear map to 768 \\
Local branch      & Conv1d $256\to128$ (kernel 5), GELU, linear $128\to128$; \\
                  & word projection $768\to128$ \\
Text adapter      & bottleneck 64, residual scale $\alpha=0.05$, output layer set to zero \\
Scores and losses & temperature $\tau=0.07$, local weight $\lambda=0.7$, pooling softness $\eta=0.1$, \\
                  & consistency weight $\beta=0.1$ \\
Masking           & one block of 4 time bins, probability 0.5, learned mask vector per lead \\
Optimizer         & AdamW, weight decay 0.01, gradient-norm clip 1.0, batch 64 \\
Learning rates    & lead GRUs, spatial Transformer, mask vectors: $3\times10^{-4}$ \\
                  & temporal Transformer and projection: $5\times10^{-5}$ \\
                  & summary token and positional embeddings: $2\times10^{-5}$ \\
                  & local branch and word projection: $3\times10^{-4}$; adapter: $10^{-5}$ \\
Schedule          & constant learning rates \\
Evaluation        & 100-way sentence retrieval \\
\bottomrule
\end{tabular}
\end{table}

\section{Baseline implementations}
\label{app:baselines}

We compare GLANCE with adaptations of SSENSE, DEEPER, BPR, and
BrainMosaic on four recordings, one per participant:
\emph{Spider-Man: Homecoming} (Subject~2), \emph{Cars~2} (Subject~3),
\emph{Shrek} (Subject~4), and \emph{Toy Story} (Subject~6).
Within each recording, all models use the same three temporally
blocked splits. For each split, models are evaluated on the same
test queries and distractors under the standard and duration-matched
100-way retrieval protocols described in Section~\ref{sec:setup}.

\paragraph{SSENSE.}
We use the electrode-wise encoding and averaging architecture of
\citet{liu2025ssense} for sentence retrieval across the four baseline
recordings. For each sentence, a shared ResNet-18 independently
encodes each electrode's single-channel $50\times103$ superlet
spectrogram. We average the electrode embeddings and
$\ell_2$-normalize the resulting neural vector.
The primary comparison uses SSENSE's original frozen CLIP
text encoder to produce $\ell_2$-normalized sentence embeddings.
We train the neural encoder with Adam using a one-directional
neural-to-text InfoNCE loss with in-batch negatives and a temperature
of $0.07$. To assess the effect of the text encoder, we also
retrain SSENSE with EmbeddingGemma targets on Subject~2's
Spider-Man: Homecoming and Subject~3's Cars~2.

\paragraph{BPR.}
We adapt the BPR architecture of \citet{mcguire2025bpr} for
sentence-level sEEG-to-text retrieval. At each time bin, we concatenate
50 frequency features from each of the $C$ retained contacts in the
recording and project the resulting $50C$-dimensional vector to 512
dimensions. The neural encoder uses a learned summary token, learned
temporal positional embeddings, and three Transformer layers with eight
attention heads and hidden width 512. We project the summary token
output to 768 dimensions and $\ell_2$-normalize it.

For the primary comparison, the text encoder consists of frozen
DistilBERT-base-uncased followed by one trainable Transformer
adaptation layer. We retain BPR's residual connection to the
layer-normalized DistilBERT representations and use the
$\ell_2$-normalized adapted [CLS] representation for retrieval.
To assess the effect of the text encoder, we also retrain BPR with
EmbeddingGemma targets on Subject~2's \emph{Spider-Man: Homecoming}
and Subject~3's \emph{Cars~2}.

We adapt BPR's inverse-cloze training objective to sentence retrieval
by pairing each complete neural sentence window with its transcript.
Training uses a one-directional neural-to-text InfoNCE loss with
temperature $0.07$ and a uniformity regularization weight of $0.1$.
We exclude examples with the same normalized transcript identity from
one another's negatives. We optimize with AdamW using a learning rate
of $10^{-4}$, weight decay of $0.1$, and batch size 128. Training uses
10 epochs of linear warmup followed by linear learning-rate decay,
gradient-norm clipping at 1.0, and early stopping with patience five.

\paragraph{DEEPER.}
We adapt DEEPER \citep{mcguire2024deeper} for sentence-level
sEEG-to-text retrieval. At each time bin, we concatenate 50 superlet
frequency features from each of the $C$ retained contacts in the
recording. A learned linear projection maps the resulting
$50C$-dimensional vector to 512 dimensions. We add learned temporal
positional embeddings, prepend a learned summary token, and mask
padded time bins. The neural encoder comprises six Transformer layers
with eight attention heads, feed-forward width 2048, and dropout
$0.3$. We project the summary token output to 768 dimensions and
$\ell_2$-normalize it. The text representation is the [CLS] embedding
from frozen DistilBERT. We train only the neural encoder and
projection layers.

We use a sentence-level adaptation of inverse-cloze training. For
a sentence with $N$ aligned words, we sample a contiguous span of
$\max(1,\lfloor 0.3N\rfloor)$ words and use their timestamps to
identify the overlapping neural time bins, which form the training
query. We remove the selected words from the paired transcript with
probability $0.9$, unless doing so would leave it empty. Training
uses a one-directional neural-to-text InfoNCE loss with temperature
$0.07$, in-batch negatives, and five hard negatives selected by BM25
for each query.

We optimize with AdamW using a learning rate of $10^{-4}$, weight
decay of $0.01$, and gradient-norm clipping at $1.0$. The learning
rate increases linearly over the first 10\% of training steps and
decays linearly thereafter. We select the checkpoint with the highest
validation R@10 using complete neural sentence windows. At test time,
DEEPER uses complete neural sentence windows to rank transcripts under
the same temporally blocked standard and duration-matched 100-way
retrieval protocols as the other models.

\paragraph{BrainMosaic.}
We implement a retrieval adaptation of BrainMosaic
\citep{li2026brainmosaic}. The neural encoder combines a
ModernTCN backbone with a Transformer encoder--decoder and
learned query slots. We retain all 50 frequency features per
contact by flattening the contact and frequency dimensions,
giving an input of shape
$[\text{contacts}\times\text{frequencies},\text{time}]$.
The padded sentence windows are processed with temporal patch
size and stride five, producing 20 temporal tokens.
We use one query slot for the global sentence embedding and
additional slots for semantic-unit embeddings. 
% The semantic-unit
% slot count is set to the maximum number of units per sentence
% across the training, validation, and test splits.

Our adaptation uses frozen EmbeddingGemma to provide centered
256-dimensional representations for sentences and semantic
units. Semantic units are constructed using the released
clustering procedure, with embedding centering based on the
training split. Training runs using a
cosine-alignment loss and a semantic-unit InfoNCE loss weighted
by $0.2$. We select the checkpoint with the highest validation
R@10.

At evaluation, we rank transcripts by cosine similarity between
the predicted global sentence embedding and their text embeddings.
We use the same test queries and distractors as the other models
under both the standard and duration-matched 100-way retrieval
protocols. Sentence-level alignment is trained with a cosine loss,
whereas the contrastive term operates on semantic-unit slots.
The reported results characterize this adaptation under our
retrieval protocol.

\subsection{Effect of the pretrained text encoder}
\label{app:text_encoder_comparison}

To assess whether GLANCE's retrieval performance can be
attributed solely to its use of EmbeddingGemma, we retrain
BPR and SSENSE using the same pretrained text encoder on
Subject~2's Spider-Man: Homecoming and Subject~3's Cars~2.
The original configurations use DistilBERT for BPR and CLIP
for SSENSE. All configurations are evaluated using identical
temporally blocked splits and standard 100-way retrieval
protocols.

\begin{table}[h]
\centering
\small
\setlength{\tabcolsep}{5pt}
\caption{Effect of the pretrained text encoder on
standard 100-way sentence retrieval under temporally
blocked evaluation. Values are R@10 (\%), reported
as mean $\pm$ SD across three seeds.
Bold indicates the higher mean for each model and
recording.}
\label{tab:text_encoder_comparison}
\begin{tabular}{@{}llcc@{}}
\toprule
Recording & Model & Original encoder & EmbeddingGemma \\
\midrule
S2 Spider-Man
& BPR (DistilBERT)
& $\mathbf{17.3}\pm1.1$
& $14.3\pm1.6$ \\
& SSENSE (CLIP)
& $\mathbf{18.4}\pm2.2$
& $15.5\pm1.1$ \\
\midrule
S3 Cars 2
& BPR (DistilBERT)
& $\mathbf{15.1}\pm1.4$
& $12.5\pm1.6$ \\
& SSENSE (CLIP)
& $\mathbf{19.4}\pm2.0$
& $14.7\pm2.3$ \\
\bottomrule
\end{tabular}
\end{table}

As shown in Table~\ref{tab:text_encoder_comparison},
both BPR and SSENSE achieve higher mean R@10 with their
original text encoders on both recordings. Replacing
their original encoders with EmbeddingGemma reduces
mean R@10 by 2.6--3.0 percentage points for BPR and
2.9--4.7 percentage points for SSENSE. These findings
suggest that the choice of EmbeddingGemma alone does
not explain GLANCE's retrieval performance.
\section{Within-participant cross-movie experiments}
\label{app:cross_movie}

We examine three training settings to assess generalization
across movies and the benefits of incorporating additional
recordings: leave-one-movie-out training, pooled training,
and cross-movie pretraining followed by fine-tuning.
All experiments are conducted within participants across
the 13 movie recordings, using the same target test
partitions and evaluation candidates for the corresponding
training strategies.

\subsection{Generalization to held-out movies}

To investigate whether GLANCE learns neural--text alignment
that generalizes across movies, we conduct a leave-one-movie-out
experiment within each participant. For each target movie,
we train GLANCE on all other movies viewed by the same
participant, excluding the target movie from paired training.
We additionally remove from the training data any sentences
whose normalized transcripts also occur in the target movie's
test partition. We repeat this procedure with each of the
13 movie recordings serving as the held-out target.
For comparison, we report the results of GLANCE trained
exclusively on the target movie's training partition,
with both models evaluated on the same target test partition.

\begin{table}[H]
\centering
\small
\setlength{\tabcolsep}{4pt}
\renewcommand{\arraystretch}{1.1}
\caption{Within-participant generalization to held-out movies.
Target only denotes training on the target movie's training
partition, while Other movies denotes training on all remaining
movies viewed by the same participant, with unlabeled target
neural data used only for normalization.
Both models are evaluated on the same target test partition.
Values are R@10 (\%), reported as mean $\pm$ SD across
three seeds. Bold indicates the higher mean within each
evaluation protocol. The random-ranking reference is 10\%.
LOTR denotes Lord of the Rings.}
\label{tab:cross_movie_transfer}
\begin{tabular}{@{}llcccc@{}}
\toprule
& & \multicolumn{2}{c}{Standard R@10}
  & \multicolumn{2}{c}{Duration-matched R@10} \\
\cmidrule(lr){3-4}\cmidrule(l){5-6}
Subject & Target movie
& Target only & Other movies
& Target only & Other movies \\
\midrule
2 & Spider-Man
& $\mathbf{19.0}\,{\scriptstyle\pm1.4}$
& $17.6\,{\scriptstyle\pm1.0}$
& $\mathbf{16.7}\,{\scriptstyle\pm0.4}$
& $15.7\,{\scriptstyle\pm0.3}$ \\
& Venom
& $14.4\,{\scriptstyle\pm1.5}$
& $\mathbf{16.9}\,{\scriptstyle\pm3.4}$
& $13.2\,{\scriptstyle\pm1.7}$
& $\mathbf{16.4}\,{\scriptstyle\pm3.7}$ \\
& Guardians 1
& $18.6\,{\scriptstyle\pm3.1}$
& $\mathbf{20.9}\,{\scriptstyle\pm9.3}$
& $17.3\,{\scriptstyle\pm3.9}$
& $\mathbf{20.0}\,{\scriptstyle\pm9.5}$ \\
& Guardians 2
& $19.2\,{\scriptstyle\pm4.0}$
& $\mathbf{22.1}\,{\scriptstyle\pm7.1}$
& $17.6\,{\scriptstyle\pm3.3}$
& $\mathbf{20.6}\,{\scriptstyle\pm5.9}$ \\
\midrule
3 & Cars 2
& $\mathbf{15.9}\,{\scriptstyle\pm0.5}$
& $15.5\,{\scriptstyle\pm1.4}$
& $\mathbf{14.6}\,{\scriptstyle\pm0.7}$
& $\mathbf{14.6}\,{\scriptstyle\pm1.1}$ \\
& LOTR 1
& $17.7\,{\scriptstyle\pm2.6}$
& $\mathbf{17.9}\,{\scriptstyle\pm2.6}$
& $16.9\,{\scriptstyle\pm2.8}$
& $\mathbf{17.6}\,{\scriptstyle\pm3.9}$ \\
& LOTR 2
& $16.5\,{\scriptstyle\pm1.0}$
& $\mathbf{16.8}\,{\scriptstyle\pm0.7}$
& $\mathbf{16.0}\,{\scriptstyle\pm0.8}$
& $\mathbf{16.0}\,{\scriptstyle\pm1.4}$ \\
\midrule
4 & Shrek
& $12.2\,{\scriptstyle\pm3.1}$
& $\mathbf{13.0}\,{\scriptstyle\pm1.4}$
& $11.8\,{\scriptstyle\pm1.7}$
& $\mathbf{11.9}\,{\scriptstyle\pm1.6}$ \\
& The Incredibles
& $\mathbf{12.1}\,{\scriptstyle\pm1.2}$
& $9.9\,{\scriptstyle\pm2.0}$
& $\mathbf{12.2}\,{\scriptstyle\pm1.3}$
& $9.9\,{\scriptstyle\pm1.5}$ \\
& Megamind
& $\mathbf{13.9}\,{\scriptstyle\pm0.3}$
& $9.3\,{\scriptstyle\pm0.7}$
& $\mathbf{12.1}\,{\scriptstyle\pm1.2}$
& $8.5\,{\scriptstyle\pm1.3}$ \\
\midrule
6 & Toy Story
& $\mathbf{12.7}\,{\scriptstyle\pm1.0}$
& $11.6\,{\scriptstyle\pm0.5}$
& $\mathbf{11.9}\,{\scriptstyle\pm1.0}$
& $11.4\,{\scriptstyle\pm2.2}$ \\
& Megamind
& $\mathbf{13.8}\,{\scriptstyle\pm0.7}$
& $10.7\,{\scriptstyle\pm1.3}$
& $\mathbf{12.2}\,{\scriptstyle\pm1.1}$
& $11.1\,{\scriptstyle\pm2.2}$ \\
& Coraline
& $\mathbf{13.4}\,{\scriptstyle\pm2.2}$
& $9.3\,{\scriptstyle\pm1.8}$
& $\mathbf{14.1}\,{\scriptstyle\pm2.8}$
& $9.2\,{\scriptstyle\pm2.4}$ \\
\bottomrule
\end{tabular}
\end{table}

\subsection{Pooled cross-movie training}

We next examine whether training on additional movie
recordings improves retrieval on a target movie.
For each target movie, we augment its training partition
with neural--transcript pairs from all other movies viewed
by the same participant and jointly train GLANCE on the
pooled dataset. We repeat this experiment for each of the
13 recordings, comparing pooled and target-only training
on identical target test partitions and evaluation candidates.

\begin{table}[H]
\centering
\small
\setlength{\tabcolsep}{4pt}
\renewcommand{\arraystretch}{1.1}
\caption{Effect of pooled cross-movie training on sentence
retrieval. Target only uses the target movie's training
partition, while Pooled additionally incorporates recordings
from other movies viewed by the same participant.
Values are R@10 (\%), reported as mean $\pm$ SD across
three seeds. Bold indicates the higher mean within each
evaluation protocol. LOTR denotes Lord of the Rings.}
\label{tab:cross_movie_pooled}
\begin{tabular}{@{}llcccc@{}}
\toprule
& & \multicolumn{2}{c}{Standard R@10}
  & \multicolumn{2}{c}{Duration-matched R@10} \\
\cmidrule(lr){3-4}\cmidrule(l){5-6}
Subject & Target movie
& Target only & Pooled
& Target only & Pooled \\
\midrule
2 & Spider-Man
& $19.0\,{\scriptstyle\pm1.4}$
& $\mathbf{19.1}\,{\scriptstyle\pm1.7}$
& $16.7\,{\scriptstyle\pm0.4}$
& $\mathbf{17.4}\,{\scriptstyle\pm1.6}$ \\
& Venom
& $14.4\,{\scriptstyle\pm1.5}$
& $\mathbf{18.0}\,{\scriptstyle\pm3.3}$
& $13.2\,{\scriptstyle\pm1.7}$
& $\mathbf{17.1}\,{\scriptstyle\pm3.5}$ \\
& Guardians 1
& $18.6\,{\scriptstyle\pm3.1}$
& $\mathbf{23.8}\,{\scriptstyle\pm7.9}$
& $17.3\,{\scriptstyle\pm3.9}$
& $\mathbf{21.4}\,{\scriptstyle\pm9.0}$ \\
& Guardians 2
& $19.2\,{\scriptstyle\pm4.0}$
& $\mathbf{22.8}\,{\scriptstyle\pm3.1}$
& $17.6\,{\scriptstyle\pm3.3}$
& $\mathbf{20.1}\,{\scriptstyle\pm4.1}$ \\
\midrule
3 & Cars 2
& $15.9\,{\scriptstyle\pm0.5}$
& $\mathbf{17.2}\,{\scriptstyle\pm1.9}$
& $14.6\,{\scriptstyle\pm0.7}$
& $\mathbf{15.8}\,{\scriptstyle\pm1.9}$ \\
& LOTR 1
& $17.7\,{\scriptstyle\pm2.6}$
& $\mathbf{20.0}\,{\scriptstyle\pm1.5}$
& $16.9\,{\scriptstyle\pm2.8}$
& $\mathbf{19.1}\,{\scriptstyle\pm1.9}$ \\
& LOTR 2
& $16.5\,{\scriptstyle\pm1.0}$
& $\mathbf{17.3}\,{\scriptstyle\pm1.5}$
& $\mathbf{16.0}\,{\scriptstyle\pm0.8}$
& $15.4\,{\scriptstyle\pm2.4}$ \\
\midrule
4 & Shrek
& $12.2\,{\scriptstyle\pm3.1}$
& $\mathbf{12.3}\,{\scriptstyle\pm2.3}$
& $\mathbf{11.8}\,{\scriptstyle\pm1.7}$
& $11.7\,{\scriptstyle\pm3.4}$ \\
& The Incredibles
& $\mathbf{12.1}\,{\scriptstyle\pm1.2}$
& $11.0\,{\scriptstyle\pm0.6}$
& $\mathbf{12.2}\,{\scriptstyle\pm1.3}$
& $10.0\,{\scriptstyle\pm0.3}$ \\
& Megamind
& $\mathbf{13.9}\,{\scriptstyle\pm0.3}$
& $12.1\,{\scriptstyle\pm1.7}$
& $\mathbf{12.1}\,{\scriptstyle\pm1.2}$
& $10.9\,{\scriptstyle\pm2.5}$ \\
\midrule
6 & Toy Story
& $\mathbf{12.7}\,{\scriptstyle\pm1.0}$
& $10.9\,{\scriptstyle\pm1.2}$
& $\mathbf{11.9}\,{\scriptstyle\pm1.0}$
& $10.7\,{\scriptstyle\pm2.0}$ \\
& Megamind
& $\mathbf{13.8}\,{\scriptstyle\pm0.7}$
& $9.4\,{\scriptstyle\pm3.5}$
& $\mathbf{12.2}\,{\scriptstyle\pm1.1}$
& $9.4\,{\scriptstyle\pm2.8}$ \\
& Coraline
& $\mathbf{13.4}\,{\scriptstyle\pm2.2}$
& $10.4\,{\scriptstyle\pm1.3}$
& $\mathbf{14.1}\,{\scriptstyle\pm2.8}$
& $9.6\,{\scriptstyle\pm0.3}$ \\
\bottomrule
\end{tabular}
\end{table}

\subsection{Cross-movie pretraining and fine-tuning}

Finally, we investigate whether neural--text alignment learned
from other movies can improve learning on a target movie
through transfer learning. For each target movie, we pretrain
GLANCE on all other movies viewed by the same participant
and subsequently fine-tune the model on the target movie's
training partition. We repeat this procedure for each of the
13 recordings.

\begin{table}[H]
\centering
\small
\setlength{\tabcolsep}{4pt}
\renewcommand{\arraystretch}{1.1}
\caption{Effect of cross-movie pretraining and fine-tuning
on sentence retrieval. Target only uses the target movie's
training partition, while Pretrain $\rightarrow$ FT
pretrains GLANCE on other movies viewed by the same
participant before fine-tuning on the target training
partition. Values are R@10 (\%), reported as mean $\pm$
SD across three seeds. Bold indicates the higher mean
within each evaluation protocol. LOTR denotes Lord of
the Rings.}
\label{tab:cross_movie_finetuning}
\begin{tabular}{@{}llcccc@{}}
\toprule
& & \multicolumn{2}{c}{Standard R@10}
  & \multicolumn{2}{c}{Duration-matched R@10} \\
\cmidrule(lr){3-4}\cmidrule(l){5-6}
Subject & Target movie
& Target only & Pretrain $\rightarrow$ FT
& Target only & Pretrain $\rightarrow$ FT \\
\midrule
2 & Spider-Man
& $\mathbf{19.0}\,{\scriptstyle\pm1.4}$
& $17.2\,{\scriptstyle\pm2.0}$
& $\mathbf{16.7}\,{\scriptstyle\pm0.4}$
& $14.7\,{\scriptstyle\pm1.5}$ \\
& Venom
& $14.4\,{\scriptstyle\pm1.5}$
& $\mathbf{18.2}\,{\scriptstyle\pm1.5}$
& $13.2\,{\scriptstyle\pm1.7}$
& $\mathbf{17.3}\,{\scriptstyle\pm2.4}$ \\
& Guardians 1
& $18.6\,{\scriptstyle\pm3.1}$
& $\mathbf{20.3}\,{\scriptstyle\pm6.8}$
& $17.3\,{\scriptstyle\pm3.9}$
& $\mathbf{18.7}\,{\scriptstyle\pm7.0}$ \\
& Guardians 2
& $19.2\,{\scriptstyle\pm4.0}$
& $\mathbf{24.7}\,{\scriptstyle\pm4.2}$
& $17.6\,{\scriptstyle\pm3.3}$
& $\mathbf{20.4}\,{\scriptstyle\pm4.0}$ \\
\midrule
3 & Cars 2
& $15.9\,{\scriptstyle\pm0.5}$
& $\mathbf{17.3}\,{\scriptstyle\pm1.0}$
& $14.6\,{\scriptstyle\pm0.7}$
& $\mathbf{15.4}\,{\scriptstyle\pm2.1}$ \\
& LOTR 1
& $17.7\,{\scriptstyle\pm2.6}$
& $\mathbf{20.6}\,{\scriptstyle\pm1.9}$
& $16.9\,{\scriptstyle\pm2.8}$
& $\mathbf{18.8}\,{\scriptstyle\pm0.3}$ \\
& LOTR 2
& $16.5\,{\scriptstyle\pm1.0}$
& $\mathbf{19.6}\,{\scriptstyle\pm1.7}$
& $16.0\,{\scriptstyle\pm0.8}$
& $\mathbf{18.8}\,{\scriptstyle\pm1.4}$ \\
\midrule
4 & Shrek
& $12.2\,{\scriptstyle\pm3.1}$
& $\mathbf{15.3}\,{\scriptstyle\pm5.4}$
& $11.8\,{\scriptstyle\pm1.7}$
& $\mathbf{14.1}\,{\scriptstyle\pm4.4}$ \\
& The Incredibles
& $\mathbf{12.1}\,{\scriptstyle\pm1.2}$
& $11.5\,{\scriptstyle\pm3.1}$
& $\mathbf{12.2}\,{\scriptstyle\pm1.3}$
& $11.5\,{\scriptstyle\pm3.0}$ \\
& Megamind
& $\mathbf{13.9}\,{\scriptstyle\pm0.3}$
& $10.8\,{\scriptstyle\pm0.8}$
& $\mathbf{12.1}\,{\scriptstyle\pm1.2}$
& $10.1\,{\scriptstyle\pm0.9}$ \\
\midrule
6 & Toy Story
& $\mathbf{12.7}\,{\scriptstyle\pm1.0}$
& $10.9\,{\scriptstyle\pm0.7}$
& $\mathbf{11.9}\,{\scriptstyle\pm1.0}$
& $10.1\,{\scriptstyle\pm0.6}$ \\
& Megamind
& $\mathbf{13.8}\,{\scriptstyle\pm0.7}$
& $11.1\,{\scriptstyle\pm1.8}$
& $\mathbf{12.2}\,{\scriptstyle\pm1.1}$
& $10.8\,{\scriptstyle\pm2.7}$ \\
& Coraline
& $\mathbf{13.4}\,{\scriptstyle\pm2.2}$
& $11.9\,{\scriptstyle\pm2.4}$
& $\mathbf{14.1}\,{\scriptstyle\pm2.8}$
& $11.8\,{\scriptstyle\pm1.4}$ \\
\bottomrule
\end{tabular}
\end{table}

Table~\ref{tab:cross_movie_finetuning} compares
pretraining followed by fine-tuning with target-only
training under both retrieval protocols.

\end{document}